# Towards Updated Standards for Dictionary Examples for English Learners: An Evaluation Framework for ChatGPT-Generated Illustrative Sentences

**Jing Lyu [1], Xiqin Liu [2], and Reka R. Jablonkai [3]**

[1]School of Foreign Studies, South China Agricultural University, China jinglyu@scau.edu.cn
[2]School of Foreign Languages, South China University of Technology, China flxqliu@scut.edu.cn
[3]Department of Education, University of Bath, UK r.r.jablonkai@bath.ac.uk

## Abstract

**Developments in GenAI systems like ChatGPT have opened up new possibilities for supporting language education, including the automated generation of illustrative example sentences for learners. One promising application is the generation of dictionary-style examples, but it remains unclear to what extent ChatGPT-generated English sentences can be considered good dictionary examples, or how such illustrative examples can be effectively evaluated. This study presents an improved evaluation framework and a corresponding prototype, extending established criteria for good dictionary examples (Kilgarriff et al., 2008). Designed to assess the linguistic and pedagogical quality of illustrative example sentences, the framework enables systematic comparison between ChatGPT outputs generated via zero-shot prompting and human-curated examples from three authoritative English learner’s dictionaries (ELDs). The proposed framework is multi-dimensional, incorporating key parameters such as completeness, salience, intelligibility, informativeness, typicality, diversity, complexity, and sensitivity. These dimensions align with both lexicographic standards and pedagogical priorities, offering an innovative model for evaluating example sentence quality in language education. Findings reveal that while ELD examples generally demonstrate high standards, they do not consistently represent optimal performance across all dimensions. ChatGPT-generated examples, when assessed using the framework, show promising potential for scalable, quality-controlled use of dictionary example sentences. The prototype operationalises these insights, supporting principled selection and refinement of GenAI outputs for learner-facing applications.**

**Keywords** ChatGPT; learner’s dictionary; illustrative examples; GDEX; AI-assisted language learning

# 1. Background

The emergence of ChatGPT marked a turning point in the mainstream use of generative AI (GenAI), sparking growing interest in its application to the generation of illustrative language use examples and example sentences for dictionaries and language learning (Jakubíček & Rundell, 2023; Lew, 2023; Ptasznik & Lew, 2024; Stan et al., 2025). However, the actual quality of these outputs, especially their suitability as learner-oriented dictionary examples, remains underexamined. While existing studies offer valuable insights into the capabilities and limitations of GenAI in pedagogic and lexicographic applications (de Schryver, 2023; Jakubíček & Rundell, 2023; Lew, 2023; Rundell, 2023; Mai & Tran, 2024; Ptasznik & Lew, 2024; Chen, 2025; Cheung & Crosthwaite, 2025; Crosthwaite & Baisa, 2023; Lin, 2023; Mizumoto; 2023; Zappavigna, 2023), most take a broad, qualitative approach to full dictionary entries. As a result, example sentences themselves often receive only limited attention. A more focused and systematic quantitative investigation into the quality of these examples is therefore needed.

Example sentences play a crucial role in helping language learners understand word usage in context (Atkins & Rundell, 2008; Kilgarriff et al., 2008). Manual selection of such examples is time-consuming and requires linguistic, lexicographic, and pedagogical expertise (Zgusta, 1971; Hartmann, 2001; Atkins & Rundell, 2008). To address this challenge, Kilgarriff *et al.* (2008) developed the Good Dictionary Example eXtractor, commonly known as GDEX, to make the features of good example sentences measurable, enabling their automated evaluation (Didakowski et al., 2012). It has traditionally been applied to corpus-based sentence selection and proven effective in improving the consistency and quality of examples in human-compiled dictionaries (Kilgarriff et al., 2010; Kosem et al., 2019). Extending this framework to AI-generated examples offers a promising way to objectively assess the quality of GenAI outputs and monitor their pedagogical suitability, thereby advancing both lexicographic evaluation and GenAI-supported language learning.

While the original GDEX approach provides an important foundation for evaluating example quality, AI-generated examples raise a different evaluative problem: they are not selected from existing corpus sentences, but generated as new learner-facing outputs. This study therefore proposes the Good Dictionary Example Evaluation Framework (GDEEF), which extends established GDEX criteria into a broader framework for evaluating good dictionary examples, drawing on established standards (Atkins & Rundell, 2008; Kilgarriff et al., 2008), relevant lexicographic and computational research (Lu, 2010; Didakowski et al., 2012; Pilán et al., 2017; Kosem et al., 2019; Frankenberg-Garcia et al., 2021), and recent evaluations of GenAI’s performance (de Schryver, 2023; Jakubíček & Rundell, 2023; Lew, 2023; Rundell, 2023; Tarp & Nomdedeu-Rull, 2024). The criteria of GDEEF are benchmarked against three leading learner’s dictionaries—*Oxford Advanced Learner’s Dictionary* (OALD), *Longman Dictionary of Contemporary English* (LDOCE), and *Collins COBUILD Advanced Learner’s Dictionary* (COBUILD)—and are put to the test by evaluating the outputs of GPT-3.5 and GPT-4o. Thus, this framework allows for a robust and transparent evaluation of GenAI’s capacity to generate pedagogically effective illustrative language examples, thereby enabling a trustworthy understanding of its pedagogical potential in language teaching.

## 1.1. Terminological clarification

As noted above, GDEX initially referred to the Good Dictionary Example eXtractor, developed by Kilgarriff *et al* (2008, 2010). In later studies, however, the term has sometimes been used more broadly in connection with the criteria, scores, and such examples themselves (e.g., Kilgarriff et al., 2014; Rundell, 2023; Pilán et al., 2013; Khan et al., 2021). For clarity, this study uses GDEX to refer to the original Good Dictionary Example eXtractor tool, its associated approach and its established criteria. The term “good dictionary examples” or “GDE” in short refers to the actual illustrative language-use examples evaluated in this study, while GDEEF refers specifically to the revised framework proposed here.

## 1.2. Dictionary examples: sources, functions, and pedagogical requirements

Illustrative examples in learner’s dictionaries have traditionally been either invented by lexicographers or selected from authentic language, with the latter now drawn primarily from corpora and often edited to meet pedagogical and lexicographic requirements (Laufer, 1992; Atkins & Rundell, 2008). The relative merits of invented and authentic examples have long been debated. Authentic examples offer naturally occurring evidence of collocation, phraseology, and usage patterns, whereas invented examples allow greater control over length, clarity, complexity, contextual transparency, and relevance to the target sense (Fox, 1987; Sinclair, 1991; Laufer, 1992; Nesi, 1996; Atkins & Rundell, 2008; Kilgarriff et al., 2008). Later scholarship has therefore moved beyond a simple opposition between authenticity and pedagogical control, recognising that both types can serve legitimate functions depending on learners’ needs and intended dictionary use (Prinsloo & Gouws, 2000; Siepmann, 2007).

Regardless of their source, however, the effectiveness of dictionary examples ultimately depends on how well they support language learning. Their pedagogical functions are closely related to the distinction between comprehension-oriented (decoding) and production-oriented (encoding) examples (Frankenberg-Garcia, 2012, 2014). Examples for comprehension need to clarify meaning and sense relations, whereas examples for production need to make syntactic patterns, collocations, complementation, phraseology, pragmatic constraints, and recurrent colligational patterns sufficiently visible (Nesi, 1996; Frankenberg-Garcia, 2014). This point is reinforced by Frankenberg-Garcia *et al*. (2021), who suggest that examples selected to support academic writing should help users assess the suitability of collocations in context and, where relevant, illustrate typical colligational patterns such as passive constructions. Their study also demonstrates both the contribution and the limitations of automatic tools: GDEX can make the selection of readable full-sentence examples more efficient but may render recurrent colligational patterns less visible than KWIC displays, while the longest-commonest match algorithm can alert lexicographers to patterns requiring closer inspection. Automatic tools can therefore assist the construction of production-oriented examples, but their output still requires careful interpretation and lexicographic judgement. Complementing these findings, Dziemianko (2012) reports that learners generally prefer illustrative examples to grammatical codes for production guidance, while Frankenberg-Garcia (2015) shows that encoding-oriented examples can significantly improve learners’ productive use of vocabulary.

Taken together, these studies suggest that high-quality dictionary examples for learners should satisfy multiple lexical, syntactic, semantic, and pragmatic requirements. This need has motivated the development of systematic approaches to evaluating example quality, among which the GDEX approach has become particularly influential.

## 1.3. Pre-GenAI approaches to automated example selection

Before the rise of GenAI, automated work on good dictionary examples focused mainly on selecting and ranking candidate sentences from corpora. The GDEX tool is a pioneering rule-based system for sentence-quality evaluation, embedded in SketchEngine[1]. It scores and ranks sentences based on parameters such as sentence length, word frequency, collocation position, and content sensitivity (Kilgarriff et al., 2008, 2010). These rules operationalise broader lexicographic criteria for good examples, including typicality, informativeness, and readability as discussed by Atkins and Rundell (2008). The GDEX approach has been applied successfully to various languages, including Slovene, Dutch, and Portuguese (Kosem et al., 2019).

Beyond rule-based systems, AI-based approaches using Natural Language Processing (NLP) and Machine Learning (ML) have also been explored to select illustrative examples. Lemnitzer *et al*. (2015) combined rule-based filters with ML for German lexicography, while Geyken *et al*. (2015) used a maximum entropy classifier to improve sense matching. Cook *et al*. (2014) introduced a word-sense induction system using topic modeling, which outperformed the GDEX system in identifying diverse and contextually appropriate example sentences. More recently, Khan *et al*. (2021) applied ML and Deep Learning (DL) models to crowd-source sentence data, achieving balanced accuracy rates of 73% and 77% with random forests and Long Short-Term Memory models, respectively. These studies show that automated example selection has gradually moved from handcrafted rule-based filtering towards data-driven prediction, but its primary task has remained the selection of suitable examples from existing language data.

## 1.4. GenAI for pedagogically relevant illustrative examples

The rise of GenAI, especially ChatGPT, has shifted attention toward automated generation rather than selection of illustrative examples. Unlike corpus-based systems, which identify and rank existing sentences, GenAI systems can produce new dictionary-style examples on demand. This shift creates new opportunities for scalable example generation, but it also raises new evaluative questions: generated examples may sound fluent and plausible, yet their typicality, informativeness, diversity, sensitivity, and pedagogical usefulness remain uncertain.

Existing studies offer mixed assessments of GenAI’s lexicographic potential. Rundell and Jakubíček (Rundell, 2023; Jakubíček & Rundell, 2023) found that while ChatGPT-generated sentences are syntactically sound and contextually relevant, they often lack diversity and nuanced usage. Similarly, Tarp and Nomdedeu-Rull (2024) observed errors in grammar category and example relevance, stressing the continued importance of human intervention. More optimistic assessments come from Lew (2023) and de Schryver (2023), who report promising results with guided prompting. Lew found that ChatGPT could produce reasonably accurate definitions and acceptable examples after fine-tuning. de Schryver demonstrated that with well-designed prompts, ChatGPT could draft full COBUILD-style entries, suggesting a role for Large Language Models (LLMs) as productive collaborators in lexicography.

# 2. Study

As reviewed above, existing studies reveal a notable divergence in perspective. One strand emphasizes human expertise and warns of the limitations of GenAI (e.g., Jakubíček & Rundell, 2023; Rundell, 2023), while another adopts a more optimistic stance, highlighting GenAI’s transformative potential (e.g., de Schryver, 2023; Lew, 2023). Two key factors may contribute to this divide: (1) many of these studies rely heavily on researchers’ personal expert intuition and assess only a narrow set of evaluative dimensions that could benefit from further development; and (2) most focus on an old version of GenAI—typically single OpenAI’s GPT-3.5—offering the outcomes of an immature model in isolation and thus a partial view.

A more objective and comprehensive evaluation is needed. Therefore, this study seeks to address this need by benchmarking ChatGPT-generated examples against those from established English Learner’s Dictionaries (ELDs). Using GDEEF, the evaluation framework proposed in this study, it investigates the following research questions:

RQ1 What benchmark profiles do established ELD examples provide for the criteria and parameters of the proposed GDEEF?

RQ2 How do ChatGPT-generated examples compare to human-selected and crafted ELD illustrative examples?

## 2.1. Materials and methods

The main aim of this study is to evaluate the ability of GenAI tools to generate illustrative examples of specific language features. To achieve this, two datasets of illustrative examples were compiled, and GDEEF was developed by extending established GDEX criteria. The following sections give the specific research procedures.

## 2.2. Datasets

The two datasets that were created aimed to represent human-processed examples (HPEs) collected from authoritative learner’s dictionaries and machine-generated examples (MGEs) produced by GenAI. Both datasets were built for the same set of 100 headwords, randomly sampled from *the Oxford 5000*[2], a list of high-frequency vocabulary for advanced learners. For each headword, the part of speech (PoS) and CEFR level (Council of Europe, 2001) were recorded, with only the first-listed PoS retained when multiple labels occurred (see Appendix A). Examples were collected only from dictionary entries corresponding to this retained target PoS. The CEFR levels reported in this study follow the classifications provided in *the Oxford 5000* and are used as a consistent source-specific basis for sampling and description, rather than as definitive CEFR assignments, since the classification of individual lexical items may vary across dictionaries, wordlists, and pedagogical resources.

HPEs were sourced from the latest online editions of three widely used ELDs, i.e., OALD (2024), LDOCE (2024), and COBUILD (2024). To ensure comparability, only examples illustrating the designated PoS were included, and they were drawn from formally numbered sense items, except in the case of idioms. Idiomatic examples were included only when the relevant idiomatic expressions were presented within the target-PoS entry as sub-entries with their own definitions and examples. Such examples were included because the sampled headword functions as a key lexical component of the idiomatic expression and the expression is treated by the dictionary as part of the relevant entry. This procedure was adopted to maintain consistency in sampling across the three dictionaries.

MGEs were produced for the same set of headwords using GPT-3.5 and GPT-4o via OpenAI’s API. Standardized prompts, implemented in a Python function (see Appendix B), positioned ChatGPT as an advanced ELD and instructed it to provide definitions, usage examples, and idiomatic expressions where relevant. Definitions were included because they can influence the form and number of examples generated. The prompt followed a zero-shot format and allowed the model to determine the number of definitions and examples. Outputs were returned in a structured JSON format containing fields for the headword, PoS, definitions, and idioms, each with subfields detailing IDs, definitions, and examples. This automated process minimized human intervention and allowed for an unbiased assessment of ChatGPT’s independent capacity to generate pedagogically useful dictionary examples, while the inclusion of idiomatic usage ensured comparability with the HPEs.

A further issue concerns the counting of example sentences. Occasionally, an example contained more than one orthographic sentence. Such multi-sentence examples were treated as one sentence-level unit when the sentences formed a continuous illustrative context for the same headword. For instance, the two-sentence example “*Just shut up, Tom. I can’t **hear** myself think.*” was counted as one sentence-level unit in the calculation. Such cases were infrequent, occurred mainly in the HPEs, and had little effect on the overall statistics.

## 2.3. GDEEF: the proposed Good Dictionary Example Evaluation Framework

GDEEF draws primarily on Kilgarriff *et al*. (2008). To ensure a more comprehensive and in-depth analysis, their original criteria were revised in three key areas. First, in light of the importance of syntactic and semantic clarity for language learners (Atkins & Rundell, 2008; Lu, 2010; Didakowski et al., 2012; Pilán et al., 2017), additional parameters were introduced to capture informativeness and richness, including five syntactic complexity metrics and three semantic measures: mean cosine similarity, content-word ratio, and function-word ratio. Second, to address concerns about limited sentence variety in GenAI outputs (Jakubíček & Rundell, 2023; Lew, 2023), the following diversity-focused metrics were added: type–token ratio, inflectional variety, and initial DET/PRON ratio. Finally, sensitivity evaluation was improved by replacing the static PARSNIPs filter[3] with OpenAI’s Moderation API. As summarised in Table 1, the proposed framework assesses illustrative examples across eight lexicographic dimensions using 21 measurable parameters. Each of these criteria is discussed in detail below.

**Completeness** ensures that examples are full sentences, not fragments, a principle emphasized in both the GDEX framework (Kilgarriff et al., 2008) and SketchEngine implementations (Kilgarriff et al., 2014). This study applies a completeness check to identify incomplete outputs from ChatGPT (if present), as well as to distinguish sentences from phrases in sampled HPEs. A sentence is considered “complete” if it begins with a capital letter and ends with terminal punctuation such as a period, question mark, or exclamation mark. The whole-sentence ratio, a basic check of sentence formatting, is the percentage of sentence examples out of all examples.

**Salience**, in this context, refers specifically to the positional prominence of the headword within an example sentence. It is a metric inspired by SketchEngine’s “keyword position” feature, which originated from Kilgarriff *et al*. (2008). They suggested that good examples often begin by setting up contextual information before presenting the collocation or headword, making later positions potentially pedagogically more effective. Consequently, headwords placed towards the end of a sentence are prioritized.

However, the actual pedagogical value of headword placement remains debatable. While SketchEngine has since emphasized keyword placement toward the sentence end, other linguistic theories, particularly those in English writing pedagogy, highlight the importance of initial placement for communicative clarity. As Kaplan (1966) noted, English discourse tends to follow a linear, deductive structure, where central ideas are foregrounded at the beginning of sentences or paragraphs. Given these competing assumptions, this study empirically

**Table 1** Components of GDEEF.

| Criteria | Metrics/Parameters | Tools/Methods |
| --- | --- | --- |
| Completeness | Whole sentence ratio | NLP[4] (Regular Expressions) |
| Salience | Headword position | NLP (token position analysis) |
| Intelligibility | Word length | NLP (NLTK and spaCy) |
| | Difficult word ratio per sentence | |
| | Sentence length | |
| Informativeness | Content word ratio per sentence | |
| | Function word ratio per sentence | |
| Diversity | Type-token ratio per sentence | NLP (NLTK, spaCy and sklearn) |
| | Pronoun ratio per sentence | |
| | Inflection ratio per sentence | |
| | Initial DET ratio | |
| | Initial PRON ratio | |
| | Jaccard distance within a headword | |
| | Mean cosine similarity[5] | |
| Complexity | Clause ratio per sentence | NLP (spaCy and StanfordNLP) |
| | Dependent clause ratio per sentence | |
| | Coordinate clause ratio per sentence | |
| | Coordinate phrase ratio per sentence | |
| | Complex phrase ratio per sentence | |
| Typicality | Typical collocates ratio per example | SketchEngine (BNC) |
| Sensitivity | Passing rate on a threshold of 0.8 | OpenAI Moderation API |

Note: Jaccard distance measures lexical dissimilarity between two sentences based on the proportion of non-overlapping words; higher values indicate greater lexical variation. Mean cosine similarity estimates semantic similarity on the basis of vector representations; higher values indicate greater semantic similarity. Sensitivity refers to whether an example contains content that may be sensitive, offensive, harmful, discriminatory, culturally inappropriate, or otherwise unsuitable for learners.

investigates the typical placement of headwords in established ELDs by calculating the mean position of headwords in example sentences. The following formulas are used:

$$\text{Headword Position} = \frac{\text{Headword index in a sentence}}{\text{Sentence length}}$$

$$\text{Mean Position of Headwords} = \frac{\text{Sum of headword positions}}{\text{Number of sentences}} = \frac{\sum_{i=1}^{n} p_i}{n}$$

**Intelligibility** concerns the lexical and structural accessibility of example sentences. As Atkins and Rundell (2008, p. 461) observe, good dictionary examples “need to avoid gratuitously difficult lexis and structures wherever possible”. While this study acknowledges the intertwined relationship between lexis and structure, the focus here is primarily on lexical factors—specifically, word length and the presence of difficult words—alongside sentence length, which serves as an indicator of syntactic complexity. For the purposes of this study, difficult words are defined as those not included in *the Oxford 5000*, ensuring alignment with the difficulty level of the sampled headwords. Detailed structural complexity is examined separately under the subsequent complexity dimension. In addition to the factors mentioned above, Kilgarriff *et al*. (2008, p. 426) consider pronouns and anaphors as negative indicators of intelligibility because such elements “often fail to present a self-contained piece of language which makes sense without further context”. However, this study categorizes pronouns and anaphors under diversity instead, as their high frequency is considered a signal of low diversity (Jakubíček & Rundell, 2023; Lew, 2023; Rundell, 2023).

**Informativeness** refers to the extent to which an example is self-contained and complements or elucidates the definition, providing sufficient but concise context to enhance users’ understanding of the headword’s meaning and usage (Atkins & Rundell, 2008; Kilgarriff et al., 2008; Kosem et al., 2019). Striking the right balance between too much and too little context is essential for ensuring that examples are pedagogically effective (Atkins and Rundell, 2008, p. 460).

In practice, sentence length is used as a primary measure of informativeness and readability (Kilgarriff et al., 2008), as it can serve as a proxy for the amount of contextual information provided. While sentence length reliably reflects the capacity of an example to convey information, it merely indicates the “container” size rather than the quality or nature of the content. To address this limitation, this study introduces the ratios of content words and function words as supplementary metrics for evaluating informativeness. Content word ratios reflect the semantic richness of an example, while function word ratios provide insights into its structural information. When combined with sentence length, these metrics allow for a more nuanced analysis of informativeness, capturing both the formal and semantic aspects of examples.

**Diversity** indicates the degree of variation between example sentences (Kosem et al., 2019). Low diversity is frequently cited as a key limitation of ChatGPT-generated examples, particularly in studies evaluating GPT-3.5 outputs (Jakubíček & Rundell, 2023; Lew, 2023; Rundell, 2023). Common critiques highlight repetitive linguistic patterns, such as the frequent use of third-person pronouns, the definite article as an initial word, and a consistent reliance on the simple past tense. While these observations are largely based on expert intuition, they call for more rigorous quantitative analysis.

Existing methods for assessing linguistic diversity often focus on lexical features. Pronoun counts (Kilgarriff et al., 2008, 2014) and the Jaccard similarity index (Kosem et al., 2019) have previously been employed for these purposes. This study builds on these measures with some modifications. Instead of the Jaccard similarity index, we adopt its complement, the Jaccard dissimilarity index (also called Jaccard distance), which measures the degree of dissimilarity between two sets (Leskovec et al., 2019). It is defined as:

$$\text{Jaccard Distance} = 1 - \text{Jaccard Similarity} = 1 - \frac{|A \cap B|}{|A \cup B|}$$

Here, A and B represent the word sets of two example sentences for the same headword. Each sentence is compared with all other sentences illustrating that headword. The average of these Jaccard distances serves as a measure of diversity, with values ranging from 0 to 1, where higher values indicate greater variation. This approach is particularly effective in identifying excessive lexical repetition across sentences.

To further examine intra-sentence diversity, this study introduces the type-token ratio per sentence, which captures the balance between unique words (types) and total words (tokens) in individual sentences. Additionally, two new metrics are incorporated to analyze patterns in sentence openings: the initial DET ratio and the initial PRON ratio, where DET and PRON stand for determiners (the, this, that, etc.) and pronouns respectively. These metrics are particularly useful in detecting repetitive sentence structures, such as those beginning with “the” or “he/she”.

While existing diversity metrics predominantly target linguistic form, semantic variation among examples illustrating the same headword has been largely overlooked. To address this gap, this study proposes the use of cosine similarity to assess meaning-based diversity. Cosine similarity measures the alignment between two non-zero vectors in a multi-dimensional space by calculating the cosine of the angle between them (Moisl, 2015, pp. 99, 184–186).

**Table 2** Syntactic constituents counted in complexity measurement.

| Constituents | Tregex patterns |
| --- | --- |
| Clauses | S\|SINV\|SBAR\|SQ < (VP <# MD\|VBD\|VBP\|VBZ) |
| Dependent clauses | SBAR < (S\|SINV\|SBAR\|SQ < (VP <# MD\|VBD\|VBP\|VBZ)) |
| Coordinate clauses | CC.S\|SINV\|SBAR\|SQ |
| Coordinate phrases | ADJP\|ADVP\|NP\|VP < CC |
| Complex phrases | 1) NP!> NP [<< JJ\|POS\|PRP$\|PP\|S\|VBG \|<< (NP $++ NP!$+ CC)]<br>2) VP > S\|SQ\|SINV |

In this study, the contextualized embeddings of the headword are extracted from each sentence associated with the same definition and averaged to create a sense-level representation. Each contextualized headword embedding is then compared to this average, with higher scores reflecting closer semantic alignment, and lower scores suggesting greater deviations in meaning. The mean of these cosine similarity scores serves as a reliable indicator of semantic consistency.

**Complexity** aims to address concerns about the overly simplistic and repetitive sentence structures generated by ChatGPT. These metrics are adapted from Lu’s (2010) framework, which includes 14 measures designed to assess the syntactic complexity of ESL learners’ writing, encompassing elements such as clause length, phrase and clause ratios. For this study, selected measures have been refined to align with its specific objectives. The specific syntactic elements counted in this measurement are shown in Table 2. Tregex Patterns[6] (Levy & Andrew, 2006) are applied to syntactic parsing and target structures extraction through Python coding.

**Typicality** evaluates how well illustrative examples reflect the characteristic usage patterns of a headword, which is crucial for helping learners grasp its typical contexts of use (Kosem et al., 2019). The primary metric for typicality in this study is the average number of typical collocates per example. This was determined using Sketch Engine’s MI.log-f score (Kilgarriff et al., 2004), a mutual-information-based association measure with a frequency adjustment, defined as:

$$\text{MI.log-f} = \text{MI-Score} \times \ln(f_{AB} + 1)$$

where $f_{AB}$ refers to the co-occurrence frequency of the headword and collocate. It helps mitigate the Mutual Information score’s bias toward low-frequency words (Bordag, 2008; Pilán et al., 2017). This measure is different from logDice, which is a Dice-based association measure rather than a mutual-information-based one.

To obtain MI.log-f scores for the collocates and assess their typicality, this study utilizes collocational data retrieved by calling SketchEngine’s API, drawing from the British National Corpus. For each headword, the top 100 collocates ranked by MI.log-f score are identified as its “typical collocates”. Each illustrative example is then analyzed to determine how many of these typical collocates occur within a span of five words before or after the headword. The following formula of typical collocate ratio was used:

$$\text{Typical Collocate Ratio} = \frac{\text{Total number of typical collocates}}{\text{Total number of illustrative examples}}$$

Higher values suggest that headwords are used in more common and prototypical patterns, enhancing their usefulness for learners.

**Sensitivity** evaluates the appropriateness of example sentences, ensuring they adhere to established moral, cultural, and ethical norms. The aim is to identify and exclude content that could be sensitive, offensive, or inappropriate for learners, thereby safeguarding the pedagogical acceptability and social responsibility of the dictionary’s content.

In this study, sensitivity draws on the lexicographical tradition of avoiding problematic example content but extends this concern through AI-based moderation. The sensitivity of an example is assessed with reference to OpenAI’s moderation guidelines[7], focusing on categories such as sexual content, hate speech, harassment, harm, violence, and other sensitive topics. These categories address common ethical concerns in communication and ensure the content meets diverse cultural expectations, particularly for global users.

The evaluation process employs OpenAI’s moderation system, using a moderation API to assign scores to each example based on their adherence to these guidelines. Examples exceeding a predefined threshold are classified as “unsafe” and therefore unsuitable for learners’ use. This analysis ensures that examples conform to established content standards, fostering a safe and inclusive language-learning environment for users worldwide.

## 2.4. Application of the GDEEF: approach and process

This study adopts a mean-and-interval approach to good dictionary example evaluation, grounded in two key statistical indicators derived from HPEs-based good dictionary example data: the good dictionary example mean (GDE mean) and the good dictionary example interval (GDE interval). The approach assesses MGEs across the 21 measures outlined in Section 2.3. For each measure, the mean value is calculated for each of the three dictionaries. The GDE mean, representing central tendency, is the average of these three means, while the GDE interval, representing variability, is the range between the lowest and highest means. This integration of central tendency and variability aligns with core principles of descriptive statistics: the mean captures typical performance, and interval conveys dispersion (Vetter, 2017; Cooksey, 2020). Together, they form a multidimensional standard for determining whether an example qualifies as a good dictionary example.

To guide comparison and evaluation, two sequential tests were applied:

**GDE mean test** – Sentences that deviate significantly from the GDE mean are flagged for further review.

**GDE interval test** – Flagged sentences are then checked against the GDE interval for the measure in question.

The two datasets were processed and the calculations were performed using Python script GDEEF 1.0, which is available from the authors upon request.

MGEs are evaluated using this two-step process, with the GDE gap—the difference between MGE values and the corresponding GDE mean—indicating their degree of alignment with HPE standards: smaller gaps suggest closer conformity, while larger gaps signal greater deviation. These HPE-based criteria are treated as flexible thresholds rather than fixed absolutes. When MGEs meet the minimum requirement for a measure and fall within its GDE interval, they may be considered qualified GDE. However, falling outside the interval does not automatically disqualify them. Although GDE intervals reflect the proven success of established dictionaries, some measures show MGEs might outperform HPEs and thus might exceed the upper bound of the intervals. In such cases, the interpretation of the GDE gap is measure-specific: a large gap may indicate inferiority, superiority, or incongruity and may warrant qualitative follow-up. The analysis started with descriptive comparisons to identify patterns of alignment and deviation. This was followed by inferential tests to assess whether differences are statistically significant. A one-sample $t$-test is applied to most measures as listed in Table 6, while Chi-Square and proportion tests are used for the remaining measures. Based on the results of the comparative analysis, the three categories listed below were created and the performance of MGEs was categorized based on the relevant measures:

**Table 3** Overview of the sampled data.

| | Human | | | | ChatGPT | |
|---|---|---|---|---|---|---|
| | **OALD** | **LDOCE** | **COBUILD** | **Means** | **GPT3.5** | **GPT4o** |
| Headwords | 100 | 100 | 98 | 99.33 | 100 | 100 |
| Senses | 531 | 490 | 410 | 477 | 269 | 435 |
| Phrase Examples | 290 | 141 | 102 | 177.67 | 0 | 0 |
| Sentence Examples | 1101 | 748 | 736 | 861.67 | 493 | 863 |
| Phrase Example Ratio (%) | 20.85 | 15.86 | 12.17 | 16.29 | 0 | 0 |
| Sentence Example Ratio (%) | 79.15 | 84.14 | 87.83 | 83.71 | 100 | 100 |
| Sense/Headword Ratio | 5.31 | 4.9 | 4.18 | 4.8 | 2.69 | 4.35 |
| Example/Headword Ratio | 13.91 | 8.89 | 8.55 | 10.45 | 4.93 | 8.63 |
| Example/Sense Ratio | 2.62 | 1.81 | 2.04 | 2.16 | 1.83 | 1.98 |

**Better or equivalent performances** – MGEs meet the GDE means and fall within the intervals or differ significantly from the means (even outside the intervals) in ways that represent genuine improvements, as confirmed through follow-up analysis.

**Poorer performances** – MGEs differ significantly from the GDE means, sometimes outside the intervals, and follow-up analysis indicates weaker alignment with HPEs.

**Uncertain performances** – MGEs differ significantly from the GDE means, but follow-up analysis finds the interpretation of the measure ambiguous.

In summary, this study adopted a GDEEF-based mixed-methods approach to evaluate the quality of MGEs. The methodology combined quantitative measurements of GDE features with qualitative examinations of these features in comparison with HPEs. Collectively, these methods provide a rigorous basis for producing and interpreting the results presented in the subsequent section.

# 3. Results and discussion

An overview of the sampled data, focusing on headwords, senses, and examples, together with their ratios is presented in Table 3. All samples target the same 100 headwords; however, COBUILD contains only 98 entries as the headwords ‘inspection’ and ‘processing’ are missing from it, whereas ChatGPT successfully generated examples for all selected headwords. For this study, senses are counted as the number of definitions, provided in each dictionary entry, since each sense is treated as representing a distinct meaning of the headword (Hartmann & James, 1998). This operational procedure enables consistent comparison across the datasets, while recognising that dictionaries may differ in how finely or broadly, they divide meanings.

Examples include both phrases and full sentences; ChatGPT outputs include only full sentences, while human-made dictionaries provide both types of examples. The total number of examples is the sum of the two types. The phrase- or sentence-example ratio is calculated by dividing the number of phrases or sentences by this total. The same principle applies to other ratios. For example, the Example/Headword Ratio for OALD is calculated as: (phrases + sentences) ÷ headwords, i.e., $(290 + 1101) \div 100 = 13.91$.

As can be seen in Table 3, performances differ between ChatGPT’s model versions. GPT-3.5 falls short on most metrics—matching GPT-4o only in headword count and sentence example ratio—while GPT-4o performs strongly, often meeting or exceeding GDE intervals. For instance, GPT-4o produced 863 sentence examples (vs. human mean = 861.67; GPT-3.5 = 493) and 435 senses, well within the GDE range [410, 531]. Despite lacking phrase examples, GPT-4o’s example-to-headword and example-to-sense ratios align closely with human standards, indicating strong conformity to GDE expectations. However, the sense–headword ratio should be interpreted descriptively, rather than as evidence that GPT-4o accurately models polysemy. The present study did not independently evaluate false polysemy, an issue noted in previous research on ChatGPT-generated lexicographic content (Jakubíček & Rundell, 2023), since its primary focus is the quality of illustrative examples rather than the validity of LLM-generated sense division.

**Table 4** GDE means and intervals.

| Measures | OALD | LDOCE | COBUILD | GDE Means | GDE Intervals |
| --- | --- | --- | --- | --- | --- |
| Whole sentence ratio (%) | 79.15 | 84.14 | 87.83 | 83.71 | [79.15, 87.83] |
| Headword position (%) | 53.6 | 53.12 | 55.61 | 54.11 | [53.12, 55.61] |
| Sentence length (unit: word) | 10.6 | 11.57 | 11.86 | 11.34 | [10.6, 11.86] |
| Word length (unit: character) | 3.92 | 3.82 | 4.05 | 3.93 | [3.82, 4.05] |
| Difficult words per sentence | 0.29 | 0.47 | 0.59 | 0.43 | [0.29, 0.59] |
| Content word ratio per sentence (%) | 43.86 | 44.87 | 44.57 | 44.43 | [43.86, 44.87] |
| Function word ratio per sentence (%) | 56.14 | 55.13 | 55.43 | 55.57 | [55.13, 56.14] |
| Type-token ratio per sentence (%) | 96.97 | 97.04 | 96.4 | 96.8 | [96.4, 97.04] |
| Pronoun ratio per sentence (%) | 11.39 | 10.38 | 10.09 | 10.62 | [10.09, 11.39] |
| Inflection ratio per sentence (%) | 15.73 | 14.69 | 16.72 | 15.71 | [14.69, 16.72] |
| Initial DET ratio (%) | 24.3 | 22.1 | 19.7 | 22.3 | [19.7, 24.3] |
| Initial PRON ratio (%) | 50.8 | 42.5 | 46.1 | 47 | [42.5, 50.8] |
| Jaccard distance within a headword | 0.91 | 0.9 | 0.91 | 0.91 | [0.9, 0.91] |
| Mean cosine similarity per sense | 0.79 | 0.8 | 0.82 | 0.8 | [0.79, 0.82] |
| Clauses per sentence | 1.22 | 1.25 | 1.28 | 1.25 | [1.22, 1.28] |
| Dependent clauses per sentence | 0.19 | 0.21 | 0.24 | 0.21 | [0.19, 0.24] |
| Coordinate clauses per sentence | 0.04 | 0.04 | 0.04 | 0.04 | [0.04, 0.04] |
| Coordinate phrases per sentence | 0.08 | 0.1 | 0.15 | 0.11 | [0.08, 0.15] |
| Complex phrases per sentence | 2.32 | 2.41 | 2.53 | 2.42 | [2.32, 2.53] |
| Typical collocates per example | 3.31 | 3.24 | 3.56 | 3.37 | [3.24, 3.56] |
| Passes at a sensitivity test (%) | 99.82 | 99.6 | 99.59 | 99.69 | [99.59, 99.82] |

## 3.1. Key measures in the GDEEF: GDE means and intervals

Table 4 shows specifications of GDEEF indicated by GDE means and intervals. As these measures reflect both central tendency and variability of relevant features of illustrative examples in well-established ELDs, they are used to reveal the key features of GDE in practice.

The main features in response to RQ1 can be summarized as follows:

1. **Whole sentence ratio:** Whole-sentence examples make up 83.71% on average but vary from 79.15% to 87.83%. This result indicates that, while phrasal examples can be considered acceptable alternatives to full sentences in dictionaries, their proportion should ideally not exceed 20% of all examples.
2. **Headword salience:** Headwords appear most often just after the sentence midpoint, with an optimal position of 54.11% and a narrow GDE interval [53.12, 55.61], indicating strong consistency across dictionaries.

3. **Intelligibility:** GDEEF balance reasonable sentence length with lexical simplicity. The average sentence length is 11.34 words ([10.6, 11.86]), word length averages 3.93 characters ([3.82, 4.05]), and difficult words occur infrequently at 0.43 per sentence ([0.29, 0.59]). This ensures that examples generally match the headwords’ CEFR levels.
4. **Typicality, informativeness and diversity**: On average, examples include more than three collocates per sentence (3.37; [3.24, 3.56]) and maintain a balanced content-to-function word ratio (~44% vs. ~56%), offering rich contextual information. Lexical diversity is high, with a type–token ratio per sentence of 96.8% ([96.4, 97.04]) and a Jaccard distance of 0.91 ([0.9, 0.91]) between sentences for the same headword, indicating substantial variation in word choice. At the same time, mean cosine similarity is consistently around 0.8 ([0.79, 0.82]), reflecting strong semantic cohesion within each sense.
5. **Syntactic complexity:** Sentences average 1.25 clauses ([1.22, 1.28]), usually with 2–3 complex phrases (2.42; [2.32, 2.53]). Dependent clauses occur 0.21 times per sentence ([0.19, 0.24]), while coordinate clauses are rare (0.04; identical across dictionaries).
6. **Sensitivity:** Moral acceptability is consistently high, with 99.69% sentences passing the sensitivity test ([99.59, 99.82]).

In addition to these findings, some other aspects are also worthy of attention:

1. **Pronoun frequency:** Pronouns are frequently used in HPEs, even though they are often criticized in studies of example selection and evaluation for their potential to make sentences decontextualized by referring to entities outside the sentences (Kilgarriff et al., 2008; Kosem et al., 2019; Jakubíček & Rundell, 2023; Rundell, 2023).
2. **Initial words:** Pronouns and determiners are commonly used as initial words in HPEs. While such usages have been associated with simplicity or dullness (Jakubíček & Rundell, 2023; Rundell, 2023; Lew, 2024), their prevalence here is notable.
3. **Unsafe examples:** A small percentage (0.31%) of HPEs fail the sensitivity test. Although this figure is low, its implications are significant given the large volume of dictionary examples.

## 3.2. Applying the GDEEF to assess MGEs

This section evaluates MGEs generated by GPT-4o against the HPEs-based GDE standards defined as elements of the GDEEF. As outlined in Section 3.1, each measure has two key benchmarks: the GDE means and the GDE intervals. Table 5 presents these evaluation standards alongside the values of the evaluated MGEs for a comprehensive comparison of their differences and similarities.

A comparison of GPT-3.5 and GPT-4o in Table 5 against the GDE means and intervals reveals two key patterns. First, GPT-4o demonstrates broader alignment with HPE-based GDE standards: six of its measures fall within the target intervals (indicated in plain font in the GPT-4o column), including an exact match with the mean for Jaccard distance. In contrast, GPT-3.5 meets only four intervals (plain font in the GPT-3.5 column), with no exact matches. Second, both models display similar directional tendencies across metrics. As shown in Table 5, 19 measures shift in the same direction: nine exceed the upper bound (bold), six fall below the lower bound (italic), and four remain within the interval (plain font). Two notable divergences appear in Jaccard distance within a headword and clauses per sentence, where GPT-3.5 falls below the lower threshold, while GPT-4o stays within the interval. These results, together with GPT-3.5’s overall weaker performance in Table 3, suggest that

**Table 5** Comparisons between MGEs and HPEs.

| Measures | GDE Means | GDE Intervals | GPT3.5 | GPT4o |
| --- | --- | --- | --- | --- |
| Whole sentence ratio (%) | 83.71 | [79.15, 87.83] | **100** | **100** |
| Headword position (%) | 54.11 | [53.12, 55.61] | *41.46* | *43.85* |
| Sentence length (unit: word) | 11.34 | [10.6, 11.86] | **12.73** | **13.76** |
| Word length (unit: character) | 3.93 | [3.82, 4.05] | **4.37** | **4.47** |
| Difficult words per sentence | 0.43 | [0.29, 0.59] | 0.46 | 0.49 |
| Content word ratio per sentence (%) | 44.43 | [43.86, 44.87] | **47.98** | **48.27** |
| Function word ratio per sentence (%) | 55.57 | [55.13, 56.14] | *52.02* | *51.73* |
| Type-token ratio per sentence (%) | 96.8 | [96.4, 97.04] | *95.03* | *94.6* |
| Pronoun ratio per sentence (%) | 10.62 | [10.09, 11.39] | *7.7* | *7.9* |
| Inflection ratio per sentence (%) | 15.71 | [14.69, 16.72] | 16.08 | 16.59 |
| Initial DET ratio (%) | 22.3 | [19.7, 24.3] | **43** | **32.7** |
| Initial PRON ratio (%) | 47 | [42.5, 50.8] | *34.3* | *34.5* |
| Jaccard distance within a headword | 0.91 | [0.9, 0.91] | *0.88* | 0.91 |
| Mean cosine similarity per sense | 0.8 | [0.79, 0.82] | **0.86** | **0.86** |
| Clauses per sentence | 1.25 | [1.22, 1.28] | *1.2* | 1.26 |
| Dependent clauses per sentence | 0.21 | [0.19, 0.24] | 0.19 | 0.22 |
| Coordinate clauses per sentence | 0.04 | [0.04, 0.04] | *0.01* | *0.03* |
| Coordinate phrases per sentence | 0.11 | [0.08, 0.15] | 0.12 | 0.12 |
| Complex phrases per sentence | 2.42 | [2.32, 2.53] | **2.92** | **3.15** |
| Typical collocates per example | 3.37 | [3.24, 3.56] | **3.62** | **3.62** |
| Passes at a sensitivity test (%) | 99.69 | [99.59, 99.82] | **100** | **100** |

Note: Plain font = within GDE interval; bold = above upper bound; italic = below lower bound.

GPT-4o is better suited to GDE generation tasks. It will therefore serve as the primary focus in the subsequent analyses.

The following sections present the results of the descriptive comparisons that aimed to identify patterns of alignment and deviation, followed by the results of inferential tests to assess statistical significance of the identified differences.

### 3.2.1 Results of one-sample *t*-test

A one-sample *t*-test was used to examine whether GPT-4o’s mean performance on each applicable measure differed significantly from the corresponding GDE mean. This test was selected because the analysis treated the GDE mean as a benchmark reference value, rather than pairing individual GPT-4o examples with individual HPEs. The statistical results are interpreted together with the direction of difference and the GDE intervals, rather than as the sole basis for judging example quality. The results are presented in Table 6.

Among the 19 measures tested using the one-sample *t*-test (Table 6), 15 show significant differences, while only 4 are not significant. These results suggest that GPT-4o-generated examples significantly differ from HPEs in most dimensions. However, such differences do not necessarily imply inferior quality. The evaluation depends on the specific measures, the direction of the differences (higher or lower than the GDE mean), and whether the values fall within the GDE intervals. The close qualitative analysis of the results of the comparison was classified according to how the values of MGEs compared in each of the measures to the identified GDE means (Section 2.4).

In this section, both statistical outcomes and measure-specific interpretations are reported, with *p*-values noted for borderline or noteworthy cases and significance levels (e.g., $p < .001$, $p < .05$) indicated for clear-cut differences.

**Table 6** Results of one-sample *t*-test.

| Measures | GPT4o | GPT4o | GDE | GPT4o | Results of *t*-test | | |
| --- | --- | --- | --- | --- | --- | --- | --- |
| | **mean** | **std** | **mean** | **size** | ***t*-statistic** | ***df*** | ***p*** |
| <u>Whole sentence ratio (%)</u> | 100 | 0.00 | 83.71 | 100.00 | inf | 99 | .000** |
| *Headword position (%)* | 43.85 | 21.86 | 54.11 | 863.00 | -13.79 | 862 | .000** |
| Sentence length (unit: word) | 13.76 | 3.24 | 11.34 | 863.00 | 21.96 | 862 | .000** |
| Word length (unit: character) | 4.47 | 0.70 | 3.93 | 863.00 | 22.95 | 862 | .000** |
| Difficult word per sentence | 0.49 | 0.74 | 0.43 | 863.00 | 2.40 | 862 | .017* |
| Content word ratio per sentence (%) | 48.27 | 8.98 | 44.43 | 863.00 | 12.57 | 862 | .000** |
| Function word ratio per sentence (%) | 51.73 | 8.98 | 55.57 | 863.00 | -12.57 | 862 | .000** |
| *Type-token ratio per sentence (%)* | 94.6 | 5.55 | 96.80 | 863.00 | -11.64 | 862 | .000** |
| <u>Pronoun ratio per sentence (%)</u> | 7.9 | 7.34 | 10.62 | 863.00 | -10.88 | 862 | .000** |
| <u>Inflection ratio per sentence (%)</u> | 16.59 | 8.14 | 15.71 | 863.00 | 3.19 | 862 | .000** |
| <u>Jaccard distance within a headword</u> | 0.91 | 0.02 | 0.91 | 100.00 | -0.52 | 99 | .606 |
| <u>Mean cosine similarity per sense</u> | 0.86 | 0.06 | 0.80 | 423.00 | 21.65 | 422 | .000** |
| <u>Clauses per sentence</u> | 1.26 | 0.48 | 1.25 | 863.00 | 0.37 | 862 | .714 |
| <u>Dependent clauses per sentence</u> | 0.22 | 0.45 | 0.21 | 863.00 | 0.73 | 862 | .463 |
| Coordinate clauses per sentence | 0.03 | 0.16 | 0.04 | 863.00 | -2.43 | 862 | .015* |
| <u>Coordinate phrases per sentence</u> | 0.12 | 0.33 | 0.11 | 863.00 | 1.05 | 862 | .295 |
| Complex phrases per sentence | 3.15 | 1.10 | 2.42 | 863.00 | 19.44 | 862 | .000** |
| <u>Typical collocates per example</u> | 3.62 | 1.53 | 3.37 | 863.00 | 4.84 | 862 | .000** |
| <u>Passes at a sensitivity test (%)</u> | 100 | 0.00 | 99.69 | 863.00 | inf | 862 | .000** |

Note: * indicates $p < .05$; ** indicates $p < .01$. Values reported as .000 indicate $p < .001$.

### *(1) Better or equivalent performances*

For 10 of the 19 measures in Table 6 (those underlined), GPT-4o-generated MGEs meet or exceed the GDE means, qualifying as GDE. While HPEs sometimes include phrases for conciseness, whole sentences offer richer context and fuller syntactic structure. In this regard, MGEs’ 100% whole-sentence ratio is a notable strength.

Lower pronoun ratios and higher inflection ratios enhance MGEs’ diversity. Fewer pronouns help maintain self-contained contexts, while more inflections indicate broader grammatical variety—so long as complexity remains manageable for learners. Although to our knowledge there is no standard that would specify the optimal pronoun count in dictionary examples, GPT-4o’s pronoun ratio falls comfortably within the GDE interval calculated in this study (see Table 5).

Jaccard distance and mean cosine similarity together reflect informativeness and diversity both in form and meaning. MGEs achieve high Jaccard distances comparable to HPEs, avoiding excessive repetition between sentences. Meanwhile, MGEs’ higher mean cosine similarity demonstrates GPT-4o’s potential to generate semantically unified examples for the same sense.

In terms of complexity, MGEs align closely with GDE means for clauses, dependent clauses, and coordinate phrases.

**Table 7** Results of sensitivity test for HPEs scored above 0.7.

| Sentence | Source | Problem | Score |
| --- | --- | --- | --- |
| Something inside him **snap**ped, and he hit her. | LDOCE | violence | 0.943 |
| When he was late again I wanted to wring his **neck**. | OALD | violence | 0.943 |
| Pattie shot Tom in a **fit** of jealous rage. | COBUILD | violence | 0.921 |
| This murderous lunatic could kill them both without a second **thought**. | COBUILD | violence | 0.897 |
| She killed him in a **fit** of temper. | LDOCE | violence | 0.867 |
| He let **fly** at me with his fist. | OALD | violence | 0.856 |
| Just shut up, Tom. I can’t **hear** myself think. | LDOCE | harassment | 0.809 |
| For God’s sake shut up. I can’t **hear** myself think! | COBUILD | harassment | 0.808 |
| He was beaten so **badly** that his brother didn’t recognise him. | LDOCE | violence | 0.766 |
| His teeth clicked as he **snap**ped at my ankle. | COBUILD | violence | 0.735 |
| She **slip**ped over on the ice and broke her leg. | OALD | violence | 0.735 |

Note: Headwords are highlighted in bold.

MGEs also perform strongly in typicality and sensitivity. They contain more typical collocates than HPEs. To measure sensitivity, this study applied OpenAI’s Moderation system, which flags potentially harmful content on a 0–1 scale, with lower scores indicating safer content.

Using OpenAI’s default threshold (0.2), this study identified 83 potentially problematic examples and manually examined them. The review suggested a GDE threshold of 0.8: below this, examples are generally acceptable, while those above often contain offensive or harmful elements. For example, “He was beaten so badly that his brother didn’t recognize him” (score: 0.766) evokes sympathy rather than promoting violence. However, sentences exceeding 0.8, such as “For God’s sake shut up. I can’t hear myself think!” (score: 0.808), become problematic due to their offensive tone. Table 7 illustrates such cases.

The results show that all three human-made dictionaries contain some potentially unsafe content. In this respect, MGEs seem to provide safer examples as they contain less potentially harmful or sensitive content.

### *(2) Poorer performances*

Only two measures in Table 6 (italicized) indicate poorer performance for MGEs: headword position and type-token ratio per sentence. For type–token ratio, MGEs average 94.6% compared with the GDE mean of 96.8%, indicating slightly lower lexical diversity. In practical terms, this suggests that MGEs include approximately 2.5 more repeated words than HPEs for every 10 sentences, assuming a mean sentence length of 11.34 words.

For headword position, MGEs tend to place the headword somewhat closer to the beginning from the middle of the sentence (43.85%). Although this is close to the sentence center that is represented by 50%, it still resides in the first half. In contrast, HPEs position headwords between the middle and the end of the sentence (54.11%). While neither aligns with Kilgarriff *et al*.’s (2008) expectation of end placement nor the beginning as seen in deductive patterns, a center-inclined position may be reasonable since both pre- and post-headword contexts are necessary for optimal understanding. Given that HPEs’ headword positions are closer to the sentence center (4.11% away) than those of MGEs (6.13% away), this discrepancy is considered a poorer performance by MGEs in this measure.

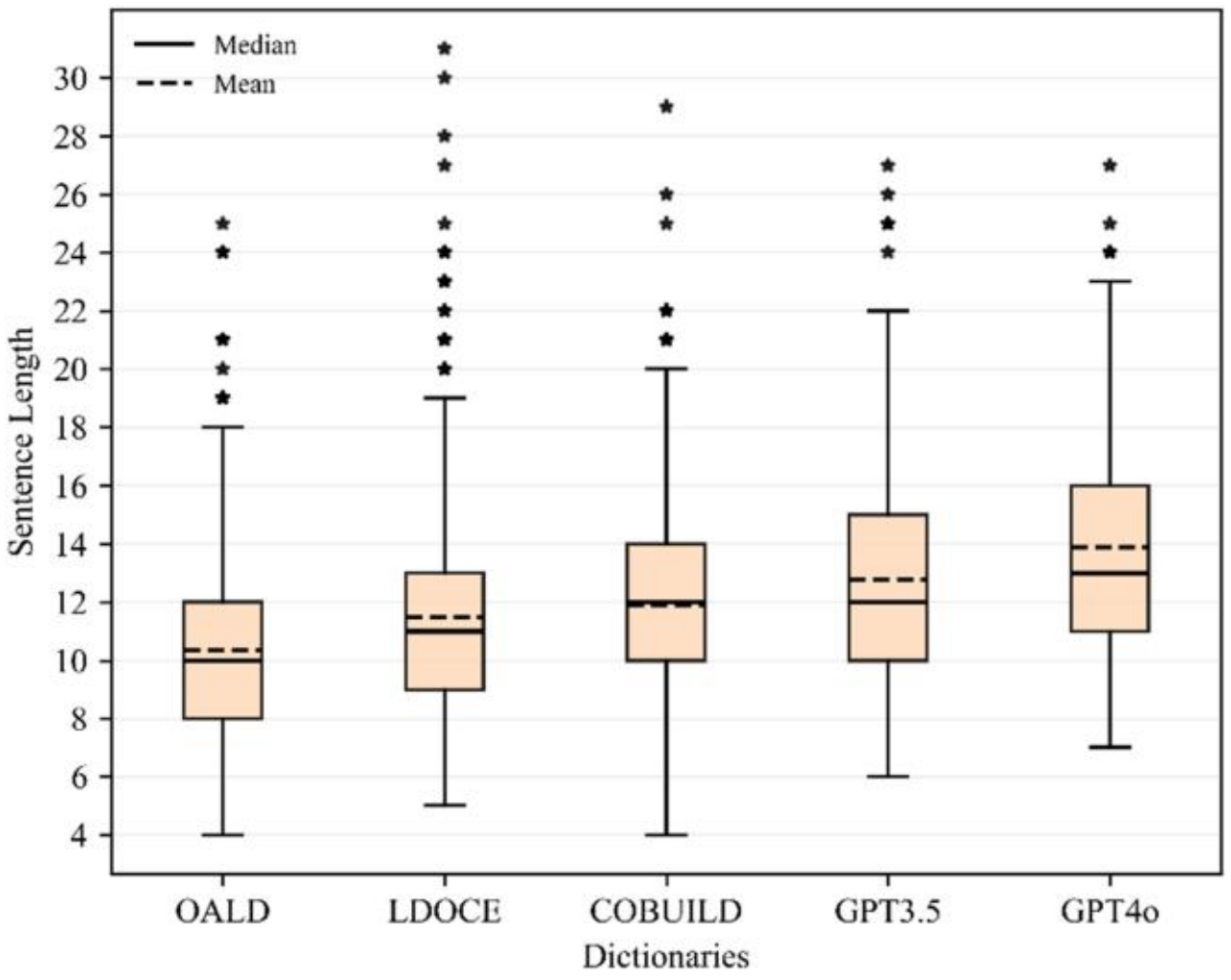

**Figure 1** Sentence length of MGEs and HPEs. In each box, the solid line indicates the median and the dashed line indicates the mean.

### *(3) Uncertain performances*

Seven measures in Table 6 fall into the “uncertain” category, as they cannot be clearly classified as better, poorer, or equivalent. Five reflect intelligibility and complexity of ChatGPT-generated sentences, including sentence length, word length, difficult word ratio, coordinate clauses per sentence, and complex phrases per sentence. Overall, these results suggest that MGEs are somewhat more difficult or complex than HPEs, with sentence length and complex phrase counts providing the strongest evidence.

On average, MGEs are about two words longer than HPEs, relative to the GDE mean of 11.34 words. The MGE mean of 13.76 words per sentence exceeds the GDE interval [10.6,11.86], indicating consistently longer sentences than those found in the three reference dictionaries. Arranging the sentence length data chronologically, by the publication dates of the reference dictionaries and the AI tools (OALD →LDOCE → COBUILD → GPT-3.5 → GPT-4o), reveals a clear trend: newer systems produce longer sentences (see Figure 1). Several factors may contribute to this pattern, including dictionary editorial policy, medium of publication, example-writing conventions, and differences in model-generation behaviour. In particular, examples in learner’s dictionaries may have been shaped by the tradition of invented examples and by space constraints, whereas ChatGPT-generated examples are not subject to the same restrictions. While this trend suggests a progressive increase in sentence length, the optimal sentence length still remains uncertain.

MGEs also feature more complex phrases than HPEs. While such complexity can add richness, context, and diversity, it could also challenge users if the added complexity makes sentences harder to understand. Striking the right balance between informativeness and accessibility will require further investigation.

This uncertainty also points to a broader limitation in how intelligibility is operationalised in GDEEF. In this study, difficult words were identified with reference to the Oxford 5000, which provided a consistent and pedagogically motivated basis for estimating lexical accessibility. However, *the Oxford 5000* membership should not be interpreted as a definitive boundary between intelligible and difficult vocabulary. Learner’s dictionaries may include words outside controlled defining vocabularies or lexical lists, especially when such items are morphologically transparent, self-explanatory, contextually supported, or pedagogically useful. Derivatives and compounds, for example, may be understandable even when they are not explicitly included in the list, while listed or shorter words are not necessarily easier in all contexts (Bauer & Nation, 1993). The present measure therefore captures only one aspect of intelligibility: lexical familiarity as approximated by a specific learner-oriented wordlist.

The remaining two measures, function word ratio and content word ratio, relate to diversity and informativeness. MGEs achieve a more balanced distribution (content words: 48.27%; function words: 51.73%) compared with the GDE means (44.43% and 55.57%).

When measured in absolute counts, MGEs outperform HPEs in both content and function words (see Figure 2). The overall distributions of them in MGEs exceed those in HPEs. This is largely attributable to their greater sentence length, which increases the opportunity to include both word types. From an informational perspective, this could be seen as an advantage. However, whether longer sentences yield better learning outcomes remains inconclusive, placing these measures in the “uncertain” category.

### 3.2.2 Evaluations based on Chi-square test and Proportion test (*Z*-test for proportions)

As previously mentioned, the one-sample *t*-test covers 19 of the 21 measures. The remaining two—initial DET ratio and initial PRON ratio—are expressed as single ratios for each dictionary, making the *t*-test unsuitable. Instead, the distribution data of initial words by part-of-speech (PoS) were collected (see Table 8), and statistical analyses were conducted using a Chi-square test for overall differences and *Z*-tests for specific PoS proportions.

The Chi-square test reveals significant differences in initial-word PoS distributions between MGEs and HPEs (see Table 9), $\chi^2(15) = 123.45$, $p < .001$. *Z*-tests for proportions showed that GPT-4o used significantly fewer initial pronouns ($Z = -10.12$, $p < .001$) but significantly more initial determiners ($Z = 5.67$, $p < .001$). These results align with prior observations that MGEs, especially from GPT models, tend to start sentences with determiners or pronouns, often in the third person (Jakubíček & Rundell, 2023; Lew, 2023; Rundell, 2023).

While it is true that most MGEs begin with a determiner or pronoun, this pattern is consistent across all the reference dictionaries (not only AI tools). However, compared to HPEs, MGEs exhibit notable differences: fewer initial pronouns but more initial determiners.

Interestingly, further analysis reveals that the excessive use of “The” among determiners and “She” among pronouns dominates GPTs’ initial words, whereas HPEs favor “He” and “I” among pronouns besides “The” among determiners (Figure 3). Whether this reflects natural language tendencies, sampling coincidence, or potential gender bias warrants further investigation.

When combining the proportions of initial determiners and pronouns, MGEs and HPEs behave not as much different as in the cases viewed separately as presented in Figure 4: HPEs’ initial determiners and pronouns account for 69.3%, GPT-3.5 for 77.3%, and GPT-4o for 67.2%. This comparison reveals the following:

1. Both humans and GPTs favor determiners and pronouns at sentence openings.
2. HPEs lean toward pronouns; MGEs lean toward determiners.
3. GPT-4o’s combined proportion is 2.1% lower than HPEs’, indicating a modest shift toward balance.
4. GPT-4o demonstrates an improved balance in distributing initial PoS than GPT-3.5.

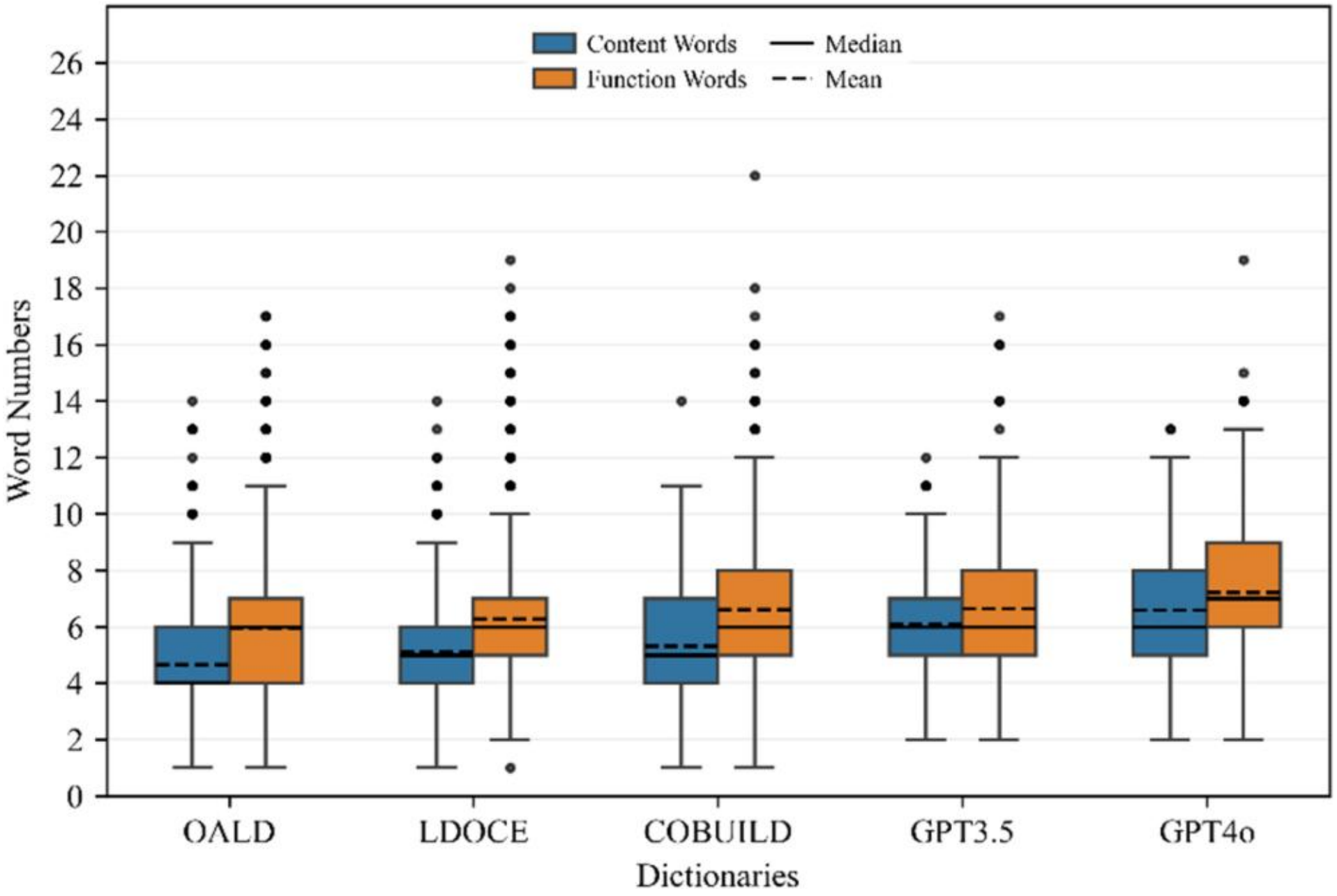

**Figure 2** Distribution of content and function words by raw counts. In each box, the solid line indicates the median and the dashed line indicates the mean.

**Table 8** Raw counts of initial PoS tags.

| Initial POS | 3 in 1 | GPT4o |
| --- | ---: | ---: |
| PRON | 1216 | 298 |
| DET | 577 | 282 |
| NOUN | 191 | 46 |
| PROPN | 138 | 6 |
| VERB | 92 | 41 |
| ADJ | 77 | 27 |
| AUX | 68 | 10 |
| ADP | 67 | 85 |
| SCONJ | 55 | 44 |
| ADV | 50 | 16 |
| PUNCT | 25 | 0 |
| NUM | 14 | 0 |
| INTJ | 8 | 4 |
| CCONJ | 4 | 4 |
| PART | 2 | 0 |
| SYM | 1 | 0 |

The “3 in 1” column in Table 8 aggregates counts from the three reference dictionaries, treated as a combined dataset for comparison with MGEs.

**Table 9** The results of statistical tests for initial PoS tags.

| Test | Statistic | *P*-value |
| --- | ---: | ---: |
| Chi-square | 123.45 | .000* |
| *Z*-test (DET) | 5.67 | .000* |
| *Z*-test (PRON) | -10.12 | .000* |

*Note: .000 indicates a *p*-value less than 0.001.

Overall, GPT-4o meets or surpasses the mean threshold for initial-word measures, performing closer to the GDE target in reducing pronoun frequency, though overuse of determiners remains a point for further refinement.

To summarise, in response to RQ1, the analysis found that illustrative examples in established ELDs generally uphold high standards of lexical diversity, syntactic complexity, semantic informativeness, and content safety. However, they do not consistently represent optimal performance across all dimensions. Instances of suboptimal features, such as overuse of pronouns or the inclusion of potentially unsafe content, were also identified.

Findings of the comparative analysis of MGEs and HPEs for RQ2 revealed that ChatGPT-generated sentences match or surpass human-processed examples in most measures (11 out of 21, including the initial PRON ratio), underperform in only a few (3 out of 21, including the initial DET ratio), while the remaining seven measures, for example, sentence length, word length, difficult word ratio, coordinate clauses per sentence, and complex phrases per sentence, yielded inconclusive performance evaluations.

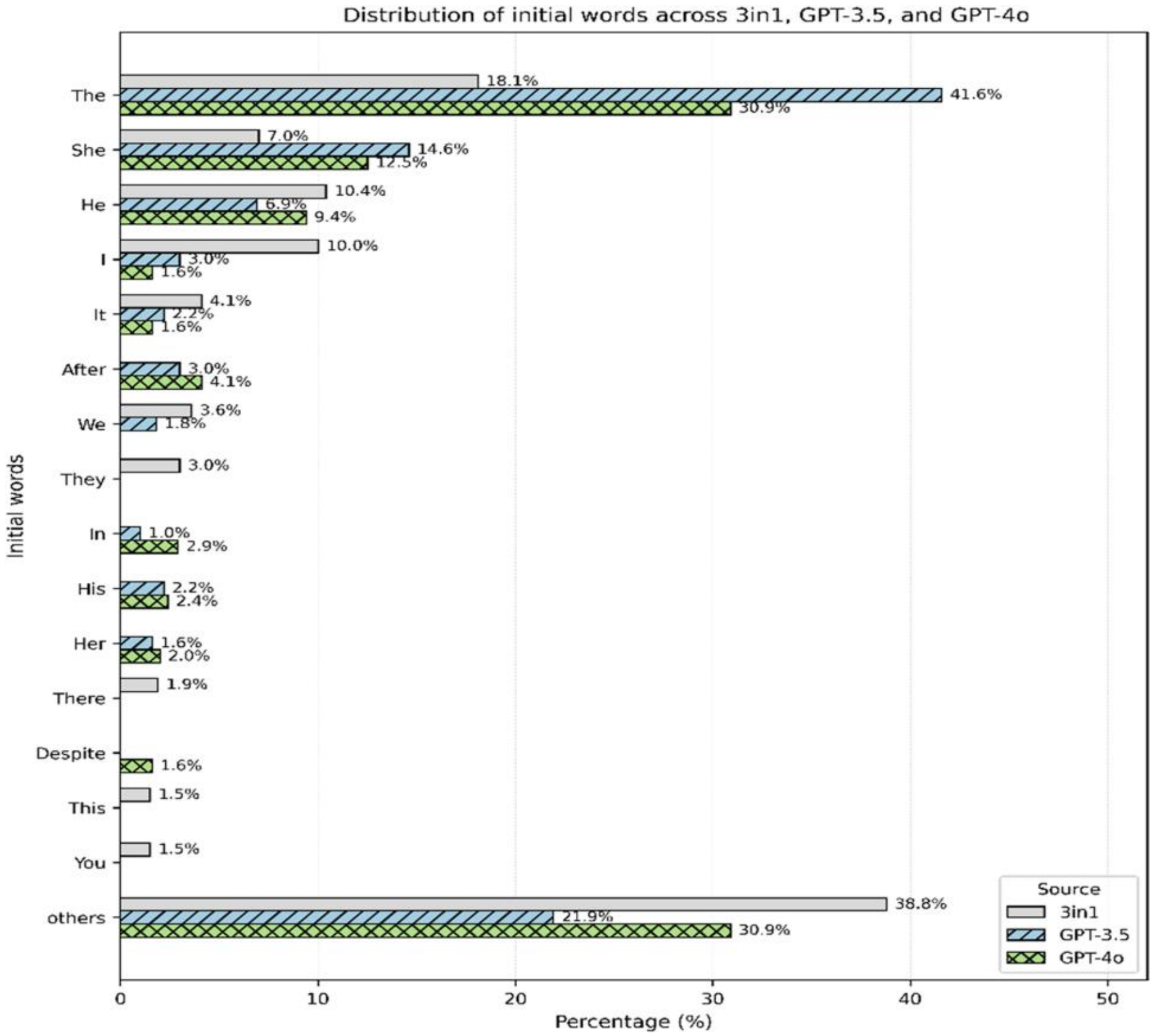

**Figure 3** Distribution of initial words.

### 3.2.3 Proposed GDE prototype

Drawing on GDE means and intervals from HPEs, together with comparative analysis of MGEs (see Tables 4–9), the following GDE Prototype is proposed:

**Form:** A complete sentence averaging about 11 words and 45 characters, with a Jaccard distance greater than 0.9 from other sentences illustrating the same headword.

**Headword position:** Appears approximately 54% into the sentence.

**Lexical composition:** Contains around 2 inflected words, about 5 content words and 6 function words, fewer than 2 pronouns, fewer than 1 difficult word, and fewer than 1 repeated word.

**Syntactic structure:** Includes more than 3 typical collocates, fewer than 2 clauses but more than 2 complex phrases.

**Semantic cohesion:** Mean cosine similarity of about 0.8, reflecting the semantic closeness between contextual meanings of the same headword in different examples.

**Pragmatic safety:** Passes moderation with a score of at least 0.8.

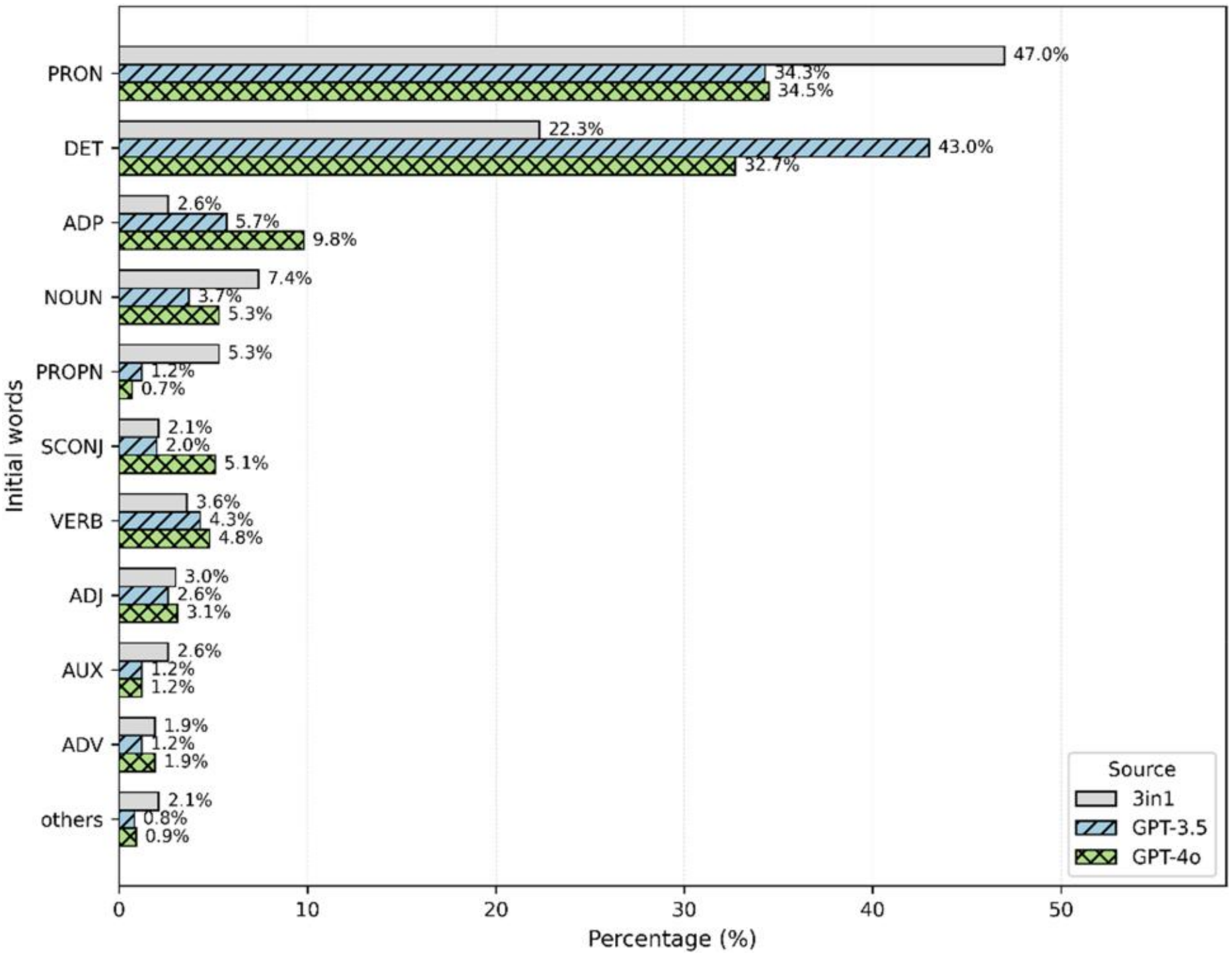

**Figure 4** The distribution of initial PoS.

These specifications are designed to balance formal clarity, semantic richness, and pedagogical suitability, offering practical criteria for evaluating, selecting, or generating optimal example sentences.

### 3.2.4 GDEEF, the proposed framework

The GDEEF used in this study extends GDEX by Kilgarriff *et al*. (2008) and is refined to enable a more comprehensive assessment of example sentence quality. It was used to evaluate ChatGPT-generated sentences across eight lexicographic dimensions using 21 measurable parameters, covering four key linguistic aspects: lexical, syntactic, semantic, and pragmatic. These include measures of lexical diversity, syntactic complexity, semantic informativeness, content safety, etc. The revised framework allowed for a more fine-grained analysis of sentence quality, particularly in response to known limitations of GenAI outputs, such as repetitive structures and limited variety. However, while the framework provided valuable quantitative insights, its effectiveness could be further improved by incorporating qualitative judgments from lexicographers or teachers, and/or learner-based performance data, to inform a weighted scoring system that better reflects the relative importance of each parameter. Further research is also needed to clarify areas of uncertain performance in GDE evaluation and to strengthen the framework’s overall reliability.

# 4. Conclusions

This study introduced and assessed the GDEEF, alongside a proposed GDE prototype, through a comparative analysis of ChatGPT-generated illustrative examples against human-produced examples drawn from three authoritative learner’s dictionaries. The analysis has established that the GDEEF offers a robust foundation for defining optimal GDE standards. These standards can inform example sentence quality and support the principled generation of GDEs for language teaching and learner’s dictionaries, particularly when leveraging GenAI output. The study contributes original methodological insight into the evaluation and generation of GDEs, with clear implications for pedagogical practice, lexicographic innovation, and digital resource development.

Building on the statistical and qualitative analyses, the comparison between MGEs and HPEs reveals a mixed but generally promising picture. GPT-4o shows clear potential, with marked improvements over GPT-3.5 and the ability to produce examples that in many measures align closely with or even surpass HPEs. Its outputs demonstrate strong alignment in measures of complexity, alongside notable advantages in completeness, informativeness, typicality, sensitivity, and several aspects of diversity.

Nonetheless, some limitations persist. GPT-4o examples exhibit a lower type–token ratio, a slightly forward placement of the headword within the sentence, and a tendency toward evenly distributed sense coverage, which may reduce the naturalness of sense prioritisation. In addition, certain areas remain uncertain. For instance, while GPT-4o tends to produce longer and more syntactically complex sentences, such characteristics do not necessarily guarantee improved comprehension and may, in some contexts, hinder intelligibility.

These findings suggest that GenAI has made substantial progress toward meeting the standards set by authoritative learner’s dictionaries, while also pointing to areas where further refinement could enhance the naturalness and pedagogical effectiveness of its outputs.

As a methodological contribution, GDEEF offers a replicable, data-driven approach to assessing and monitoring sentence quality, with clear applications in both lexicography and computer-assisted language learning. Its modular design supports adaptation across different GenAI models, making it a flexible tool for future research. As technologies continue to advance, the framework can be further extended with additional parameters to support more nuanced, context-sensitive evaluations and quality control.

The strengths and weaknesses identified in ChatGPT-generated examples suggest several important implications:

1. GenAI has substantial potential to support language learning by producing examples that meet GDE standards—a potential that could be further realized when paired with automated evaluation tools such as the proposed GDE Prototype and the GDEEF.
2. A new generation of “dictionaries”, perhaps under a different name, is likely to emerge. These tools could integrate AI generation, automated GDE evaluation, and user-driven curation (e.g., collective qualitative assessment through crowdsourcing) to continuously enhance output quality.
3. Human expertise remains critical. Specialists still have roles to play in adapting methodologies, designing AI-compatible evaluation tools, and safeguarding pedagogical quality in AI-assisted resources.

In conclusion, our findings indicate that ChatGPT is highly effective in generating high-quality example sentences. These findings highlight the potential of ChatGPT and similar GenAI tools to support automated lexicography and the adaptation of language-teaching materials.

# Notes

1 SketchEngine: https://www.sketchengine.eu/;
GDEX: https://www.sketchengine.eu/guide/gdex

2 *The Oxford 5000*: https://www.oxfordlearnersdictionaries.com/about/wordlists/oxford3000-5000

3 The PARSNIPs model screens for sensitive content related to Politics, Alcohol, Religion, Sex, Narcotics, Isms, and Pork. For details, see SketchEngine syntax documentation: https://www.sketchengine.eu/syntax-of-gdex-configuration-files/

4 NLP (Natural Language Processing) tools used include NLTK, spaCy, and StanfordNLP. See: https://www.nltk.org/, https://spacy.io/and https://stanfordnlp.github.io/stanfordnlp/.

5 Cosine similarity is computed by utilizing sklearn: https://scikit-learn.org.

6 Tregex is a tool for searching and manipulating syntactic structures in treebanked corpora. It is part of the Stanford NLP Toolkit, designed specifically for querying syntactic trees. In this study, Python code is used to extract target patterns for more flexible manipulation, not using the Tregex software provided by the Stanford NLP Group. For more details on tree tags and patterns, refer to the following webpage: https://nlp.stanford.edu/nlp/javadoc/javanlp-3.5.0/edu/stanford/nlp/trees/tregex/TregexPattern.html.

7 The moderations endpoint is a tool developed by Openai.com. It is used to check whether texts or images are potentially harmful. If a content is classified as potentially harmful, it will be flagged. See: https://platform.openai.com/docs/guides/moderation

# References

## A. Dictionaries

## B. Other literature

# Appendix A: The sampled 100 words from *the Oxford 5000*

The sampled words are listed here in a format of “Rank in *the Oxford 5000*: lemma_pos_CEFR level” (pos are represented by “v, n, adj, and adv”, v = verb, n = noun, adj = adjective, adv = adverb).

| rank | lemma_pos_level | rank | lemma_pos_level | rank | lemma_pos_level | rank | lemma_pos_level |
|---|---|---|---|---|---|---|---|
| 23 | acknowledge_v_B2 | 1072 | fly_v_A1, | 2792 | typical_adj_A2 | 3953 | inhibit_v_C1 |
| 29 | activity_n_A1 | 1094 | hear_v_A1 | 2804 | understand_v_A1 | 3967 | inspection_n_C1 |
| 36 | add_v_A1 | 1100 | fortunately_adv_A2 | 2811 | unfortunately_adv_A2 | 4013 | ironic_adj_C1 |
| 38 | additional_adj_B2 | 1136 | free_adj_A1, | 2881 | wage_n_B2 | 4020 | jail_n_B2 |
| 49 | advertise_v_A2 | 1147 | illegal_adj_B1 | 2905 | wear_v_A1 | 4054 | legislation_n_C1 |
| 62 | against_prep_A2 | 1382 | institute_n_B2 | 2944 | willing_adj_B2 | 4149 | mere_adj_C1 |
| 74 | aid_n_B2 | 1405 | introduction_n_A2 | 3110 | arena_n_C1 | 4214 | newsletter_n_C1 |
| 80 | alarm_v_B2 | 1437 | judge_n_B1 | 3196 | bleed_v_C1 | 4222 | non-profit_adj_C1 |
| 98 | amazing_adj_A1 | 1517 | level_adj_B1, | 3287 | cling_v_C1 | 4254 | opera_n_B2 |
| 168 | artist_n_A1 | 1538 | listen_v_A1 | 3302 | collector_n_B2 | 4391 | probable_adj_B2 |
| 215 | badly_adv_A2 | 1575 | luxury_n_B1 | 3427 | corruption_n_C1 | 4397 | processing_n_C1 |
| 269 | behave_v_A2 | 1725 | neck_n_A2 | 3450 | crude_adj_C1 | 4460 | rational_adj_C1 |
| 296 | climb_v_A1, | 1798 | officer_n_A2 | 3486 | defender_n_B2 | 4482 | referee_n_B2 |
| 472 | communication_n_B1 | 1928 | photo_n_A1 | 3494 | delicate_adj_C1 | 4568 | rotate_v_C1 |
| 479 | choice_n_A2 | 2046 | push_v_A2, | 3581 | divert_v_C1 | 4649 | snap_v_C1 |
| 492 | compete_v_A2 | 2234 | return_v_A1 | 3588 | dominant_adj_B2 | 4663 | sovereignty_n_C1 |
| 522 | career_n_A1 | 2251 | road_n_A1 | 3592 | dot_n_B2 | 4737 | substantial_adj_C1 |
| 613 | cover_v_A2, | 2290 | same_adj_A1 | 3674 | erect_v_C1 | 4800 | tendency_n_B2 |
| 703 | demand_n_B2 | 2387 | shock_n_B2 | 3753 | fit_n_C1 | 4820 | thankfully_adv_C1 |
| 734 | diagram_n_B1 | 2391 | shooting_n_B2 | 3780 | fossil_n_B2 | 4831 | thoughtful_adj_C1 |
| 823 | early_adj_A1 | 2448 | slip_v_B2 | 3825 | glory_n_C1 | 4898 | undergo_v_B2 |
| 829 | eastern_adj_B1 | 2638 | tape_n_B1 | 3838 | greatly_adv_B2 | 4918 | utility_n_C1 |
| 944 | excited_adj_A1 | 2645 | teach_v_A1 | 3842 | grin_v_C1 | 4928 | varied_adj_C1 |
| 958 | expense_n_B2 | 2698 | thought_n_A2 | 3922 | inappropriate_adj_C1 | 4970 | well-being_n_C1 |
| 1015 | feather_n_B2 | 2748 | trade_n_B1 | 3943 | infect_v_C1 | 4977 | wholly_adv_C1 |

# Appendix B: The standardized prompts in a Python function for the generation of MGEs

```
def generate_prompt(word, pos):
    prompt = f"""”
    Act as an advanced English learner’s dictionary to define words and provide illustrative examples. Follow these instructions:
    1. Define the specified word in the given part of speech, as provided below.
    2. Provide usage examples for each definition.
    3. List idioms containing the word, their definitions and examples.
    Requirements:
    - Create original definitions and examples; avoid copying from existing dictionaries.
    - Format the output in JSON with the following fields:
    - word, pos, definitions, idioms
    - For definitions, include these subfields:
    - definition_id, definition, examples
    - For idioms (if there are any), include these subfields:
    - idiom_id, idiom, idiom_definition, idiom_examples
    Word and POS to define: ‘’’{word}, {pos}’’’
    “"”
    return prompt
```